\documentclass{article}

\usepackage{amsmath}
\usepackage{mathtools}
\PassOptionsToPackage{numbers,sort&compress}{natbib}
\usepackage[preprint]{neurips_2026}

\usepackage[utf8]{inputenc} 
\usepackage[T1]{fontenc}    
\usepackage{hyperref}       
\usepackage{url}            
\usepackage{booktabs}       
\usepackage{amsfonts}       
\usepackage{nicefrac}       
\usepackage{microtype}      
\usepackage{xcolor}         

\usepackage{subfiles}
\usepackage{graphicx}
\usepackage{algorithm}
\usepackage{algpseudocode}
\usepackage{multirow}
\usepackage{tabularx}
\usepackage{array}
\usepackage{makecell}
\usepackage{enumitem}
\usepackage{float}
\usepackage{wrapfig}

\title{Approaching the Bit Limit: Lossless Latent Compression with Rate-Verifiable Environments}
\author{%
  Yu-Chieh Chao\textsuperscript{1,}\thanks{Correspondence to \href{mailto:ycjchao@ucdavis.edu}{ycjchao@ucdavis.edu}.} \quad
  Weyl Lu\textsuperscript{2} \quad
  Yubei Chen\textsuperscript{2} \quad
  Zhi Ding\textsuperscript{2}\\[0.3em]
  \textsuperscript{1}\,Department of Computer Science \quad
  \textsuperscript{2}\,Department of Electrical and Computer Engineering\\
  University of California, Davis
}

\begin{document}

\maketitle

\begin{abstract}

Classical compression theory follows a rate-verification paradigm: prove a lower bound on the achievable coding rate, then design codes that approach this bound. Learned image compression has largely advanced through empirical comparison instead, partly because the entropy of natural images is unknown and the distance to the optimal rate cannot be directly measured. This paper proposes a step toward bringing rate verification back into learned compression. We construct a series of simple controlled visual environments whose task-relevant semantic entropy is exactly computable, making it possible to evaluate learned compressors by their distance to a known lower bound. These environments are not intended to match the full complexity of natural images; rather, they provide rate-verifiable testbeds for developing and diagnosing compression methods before transferring them to real-world data. Within this framework, we propose {\it Progressive Lossless Latent Compression} (PLLC), a unified latent-space method that compresses latent representations of downstream task models. PLLC first learns a quantized bottleneck that meets reference performance, defined as the downstream performance of the original task model before the compression module is inserted. It then progressively strengthens rate regularization. In controlled classification and segmentation environments, this strategy preserves reference performance at coding rates approaching the known semantic entropy lower bounds. We then apply PLLC to real-world Caltech-101 classification and Cityscapes segmentation, where the exact minimum rates for preserving task performance are unknown. On both benchmarks, PLLC compresses the latent representations while maintaining the original task models' downstream performance.

\end{abstract}

\section{Introduction}
\label{sec:introduction}

Classical compression theory follows a rate-verification paradigm: characterize an information-theoretic lower bound, then construct codes that approach it. Shannon's source coding theory established this principle for lossless and rate--distortion compression~\citep{shannon1948mathematical, shannon1959coding}, and many classical coding schemes are meaningful not only because they compress well, but because their distance to the optimal rate can be analyzed under suitable source assumptions. For natural images, however, this verification paradigm is difficult to apply. Traditional image codecs rely on hand-designed transforms and heuristics~\citep{wallace1991jpeg,taubman2002jpeg2000}. Learned codecs train image transforms under a joint rate--distortion objective~\citep{balle2017end}. Subsequent work has improved both the transforms~\citep{cheng2020learned,liu2023learned,fu2024weconvene} and the probability models used to code quantized latents~\citep{balle2018variational,minnen2018joint}. Yet even when learned methods outperform previous codecs, the entropy of the natural-image distribution is generally unknown. As a result, a fundamental question remains hard to answer: how far are learned compressors from the information-theoretic limit?

This work takes a step toward bringing rate verification back into learned compression. We do not attempt to compute the entropy of natural images directly. Instead, we construct a series of deliberately simple controlled visual environments whose task-relevant semantic entropy is known by construction. These environments are not intended to match the full complexity of natural images; rather, they provide rate-verifiable testbeds in which one can directly evaluate whether a learned compressor preserves the required information losslessly while approaching a known lower bound. Concretely, we instantiate controlled environments using Atari-style Pong frames~\citep{bellemare2013arcade} and synthetic geometric scenes generated with BlenderProc~\citep{denninger2020blenderproc}, where the semantic variables are finite and their entropy can be computed exactly.

In task-relevant, or semantic, compression, the downstream objective determines which information a representation must retain~\citep{shao2021learning,liu2022task,chao2025task}.
The target might be a class label, the image itself in a reconstruction task, or a future state in a world model~\citep{ha2018world}.
The information bottleneck formalizes the trade-off between compressing the input and retaining information about a target~\citep{tishby1999information,tishby2015deep}, and its variational formulation makes this trade-off trainable in neural networks~\citep{alemi2017deep}.
For prediction tasks that share a set of invariances, \citet{dubois2021lossy} characterize the coding rate needed to preserve predictive performance.
Here we consider a specified downstream model and call compression \emph{task-lossless} when the model maintains its original task performance. We seek the lowest coding rate that meets this criterion.

Intermediate features provide a natural place to apply this criterion. Prior work has compressed detector features for transmission~\citep{choi2018deep} and trained entropy-coded bottlenecks for inference in split networks~\citep{matsubara2022supervised}.
We insert a compression module into the hidden representation of a pretrained task model. This design supports tasks with different output modalities, including classification and semantic segmentation. Within this framework, we introduce {\it Progressive Lossless Latent Compression} (PLLC), a two-stage method that first adapts a quantized latent bottleneck to preserve task performance and then progressively increases rate pressure while maintaining the lossless condition. This progressive strategy is designed to push the compressed representation toward the lossless--lossy boundary, where the coding rate can be reduced without sacrificing the downstream task.

Experiments show that PLLC achieves task-lossless compression at rates close to the known semantic lower bounds across controlled environments, including single-task, multi-task, dependency-aware, dense segmentation, and held-out generalization settings. We then test the same compression strategy on real-world data. PLLC produces compact latent codes while matching the reference classification accuracy on Caltech-101~\citep{fei2004learning} and slightly improving semantic segmentation performance on Cityscapes~\citep{cordts2016cityscapes}.

Our contributions are threefold. First, we propose a rate-verifiable methodology for learned compression: construct controlled environments with computable semantic entropy and evaluate learned compressors by their distance to the known task-relevant lower bound. Second, we develop {\it Progressive Lossless Latent Compression}, a general latent-space compression method that progressively reduces rate while preserving downstream performance. Third, we show that PLLC approaches known semantic rate limits in controlled environments and preserves or improves downstream performance on real-world classification and segmentation tasks. Together, these results suggest that simple rate-verifiable environments can serve as a useful stepping stone toward understanding and improving learned compression in domains where the true optimal rate is unknown.

\section{Method}
\label{sec:method}

\subsection{Latent Compression Framework}
\label{subsec:latent_compression_framework}

We now formulate the proposed latent compression (LC) framework.
Assume that a downstream task model can be decomposed into an encoder--decoder form:
\[
x \xmapsto{f} e \xmapsto{h} s.
\]
where $x$ is the input, $f$ is the task encoder, $e$ is an intermediate latent representation, $h$ is the decoder or task head, and $s$ is the prediction of the task model.
For a model without an explicit encoder and decoder, we choose an intermediate layer as $e$ and take the layers on either side as $f$ and $h$. The choice of layer matters because the features most useful for a given task can occur inside the network~\citep{bolya2025perception}.
\citet{ahuja2023neural} place a learned bottleneck at such a split and evaluate the resulting rate and task performance for both classification and segmentation.
Appendix~\ref{app:downstream_task_semantic_details} gives the split used for each of our tasks.

After inserting \textsc{LC} into the latent space, the map becomes
\[
x \xmapsto{f} e \xmapsto{\textsc{LC}} \bar{e} \xmapsto{h} \bar{s}.
\]
where \textsc{LC} compresses the latent representation $e$ and reconstructs a task-compatible latent representation $\bar{e}$.
The task head then predicts $\bar{s} = h(\bar{e})$.

In this work, we adopt a simple and general instantiation of \textsc{LC}.
Given the latent representation $e$, \textsc{LC} consists of three basic operations:
\[
e
\xmapsto{g_f}
y
\xmapsto{Q}
\bar{y}
\xmapsto{g_b}
\bar{e}.
\]
Here, $g_f$ is the forward transform, $Q$ is the quantizer, and $g_b$ is the backward transform.
The forward transform $g_f$ maps the original task latent representation into a compressible latent space.
The quantizer $Q$ can be instantiated as a simple rounding quantizer,
\[
\bar{y}=Q(y)=\lfloor y \rceil .
\]
It can also be instantiated as a quantizer equipped with an entropy model like Dictionary-based Cross-Attention Entropy model (DCAE)~\citep{lu2025learned}, which produces the probability distribution required for coding rate estimation and entropy coding. 
In this case, the output $\bar{y}$ may be a refined version of the quantized representation , rather than a simply quantized version. Finally, The backward transform $g_b$ maps the (refined) quantized representation back to the task-compatible latent space.



\subsection{Rate--Distortion Objectives}
\label{subsec:rate_distortion_objectives}

We next define the two central objectives for a compressor: distortion and rate.

\paragraph{Distortion.}
Distortion is directly inherited from the downstream task loss.
Minimizing the distortion of the compressed representation is equivalent to minimizing the original task loss:
\[
\mathcal{L}_{\mathrm{dist}}(\bar{s}, s^{\star})
=
\ell_{\mathrm{task}}(\bar{s}, s^{\star}),
\]
where $s^{\star}$ denotes the ground-truth task target, and $\bar{s}$ is the prediction obtained from the reconstructed latent representation $\bar{e}$. For $N$ downstream tasks, the distortion loss can be naturally extended to:
\[
\mathcal{L}_{\mathrm{dist}}
=
\sum_{i=1}^{N}
\alpha_i
\ell_i(\bar{s}_i,s_i^\star),
\]
where $\ell_i(\bar{s}_i,s_i^\star)$ is the loss for the $i$-th task, and $\alpha_i$ is the corresponding weight.

\textit{lossless compression.}
Exact lossless reconstruction of the latent representation requires the latent representation to be perfectly reconstructed, then the task output remains unchanged, and thus $\mathcal{D} = \mathcal{D}_{\mathrm{ref}}$, where $\mathcal{D}$ denotes the distortion of the compressed model, and $\mathcal{D}_{\mathrm{ref}}$ denotes the distortion of the model without latent compression. We generalize this condition to the non-degradation setting:
\[
\mathcal{D}
\leq
\mathcal{D}_{\mathrm{ref}}.
\]

The generalized losslessness does not require the latent representation to be exactly reconstructed. 
Instead, it only requires no downstream-task degradation, providing a more relaxed constraint and allows us to push the coding rate toward its limit.

The distortion $\mathcal{D}$ can be empirically estimated on the training set or the test set using the task loss:
\[
\mathcal{D}
=
\mathbb{E}_{x\sim p_{\mathrm{empirical}}}
\left[
\mathcal{L}_{\mathrm{dist}}(\bar{s},s^\star)
\right].
\]
We also report task-specific metrics such as classification accuracy and mean intersection over union (mIoU) for segmentation.


\paragraph{Rate.}
Entropy models can exploit dependencies across channel groups~\citep{he2022elic} or combine several sources of spatial and channel context~\citep{jiang2023mlicpp} to estimate the probabilities of quantized latents.
Our quantizer $Q$ uses DCAE~\citep{lu2025learned} to estimate coding rate from a hyperprior, previously decoded blocks, and a learned dictionary.
DCAE first applies rounding quantization to $y$ and obtains
\[
\hat{y}= \lfloor y \rceil.
\]
It then estimates the residual and the distribution parameters in a block-wise autoregressive manner, conditioned on hyperprior information. Specifically, the latent representation is divided into blocks.
For the $i$-th block, DCAE estimates a residual $r_i$ and the distribution parameters $(\mu_i,\sigma_i)$ as
\[
\begin{aligned}
r_i
&=
f_R
\left(
\mathcal{F}_z,
\overline{y}_{<i},
\mathcal{F}_{\mathrm{dict},i},
\hat{y}_i
\right),\\
\mu_i, \sigma_i
&=
f_E
\left(
\mathcal{F}_z,
\overline{y}_{<i},
\mathcal{F}_{\mathrm{dict},i}
\right).
\end{aligned}
\]
Here,
$\mathcal{F}_z$ is the global hyperprior feature computed from $y$.
$\mathcal{F}_{\mathrm{dict},i}$ is the dictionary-based prior feature for the $i$-th block, produced from a learnable dictionary.
$\overline{y}_{<i}$ denotes the context information from the previous $i-1$ blocks.
$\hat{y}_i$ is the rounded quantized representation of the current block.
$f_{\mathrm{R}}$ is the residual prediction model, and $f_E$ is the entropy model.
The refined representation is given by
\[
\overline{y}_i = \hat{y}_i + r_i.
\]

After obtaining the distribution parameters $\mu_i$ and $\sigma_i$, the probability of each quantized block is modeled by a Gaussian distribution convolved with a unit-width uniform distribution:
\[
p(\hat{y}_i \mid \Omega_i)
=
\left(
\mathcal{N}(\mu_i,\sigma_i^2)
*
\mathcal{U}\left(-\frac{1}{2},\frac{1}{2}\right)
\right)(\hat{y}_i),
\]

where $\Omega_i$ denotes all context information used by the entropy model to estimate the probability of the $i$-th block, ensuring that the following factorized estimation of the overall rate is valid:

\[
\mathcal{L}_{\mathrm{rate}}
=
\hat{\mathcal{R}}
=
-\sum_i \log_2 p(\hat{y}_i \mid \Omega_i),
\]


\textit{Optimal compression.}
In controlled environments where an information-theoretic lower bound on the rate is available, we define a task-lossless compressor as optimal if its rate reaches the lower bound:
\[
\mathcal{R} = \mathcal{R}_{\mathrm{lower\text{-}bound}}.
\]
That is, under the task-lossless condition, the compressor is optimal if it preserves the downstream-task information while using no more bits than the information-theoretic lower bound.

In controlled settings, we estimate the rate using the entropy model, so as to exclude redundancy introduced by a particular implementation of entropy coding.
In realistic settings, when comparing with other codecs, we estimate the rate by the average code length produced by entropy coding. If side information, such as hyperprior~\citep{balle2018variational}, is also considered, its bitrate is included in $\mathcal{R}$ as well.

\subsection{Progressive Lossless Latent Compression (PLLC)}
\label{subsec:progressive_rate_distortion_optimization}

Classical compression methods achieve rate--distortion trade-offs through carefully designed parameters that control the algorithm.
In learned compression, the trade-off is usually achieved by introducing a multiplier $\lambda$:
\[
\mathcal{L}
=
\mathcal{L}_{\mathrm{rate}} + \lambda \mathcal{L}_{\mathrm{dist}}.
\]
By training models with a series of fixed $\lambda$ values, one can obtain a family of compressors with different rate--distortion behaviors~\citep{balle2018variational,minnen2018joint,lu2025learned}. 
Constrained approaches update a Lagrange multiplier during training to meet a target distortion~\citep{rezende2018taming,vanrozendaal2020lossy}.
Other methods balance the rate and distortion gradients directly~\citep{zhang2025balanced} or use feedback controllers to update multipliers~\citep{stooke2020responsive,sohrabi2024pi}.

The goal of lossless latent compression is to obtain the lowest possible coding rate under the generalized lossless condition.
This motivates us to use a two-stage heuristic dynamic trade-off method called progressive lossless latent compression (PLLC), which provides simple and robust control over the training process.

\paragraph{Stage 1: Latent Quantization Adaptation (LQA).}
In the first stage, we instantiate $Q$ as rounding quantization and train the forward transform $g_f$, quantizer $Q$, and backward transform $g_b$ without the entropy model. 
We optimize only the distortion loss:
\[
\mathcal{L}
=
\mathcal{L}_{\mathrm{dist}}.
\]
The goal of this stage is to adapt the task model to the quantized latent space, allowing it to compensate for the perturbation introduced by rounding before any rate pressure is applied.
When $\mathcal{D}
\leq
\mathcal{D}_{ref}$, the compressed model reaches the lossless condition, and we proceed to the second stage.

\paragraph{Stage 2: Hysteretic Progressive Optimization (HyPO).}
In the second stage, we instantiate $Q$ with DCAE~\citep{lu2025learned}, which includes rounding quantization and an entropy model for estimating $\mathcal{L}_{\mathrm{rate}}$. 
We train the full compression module, including $g_f$, $Q$, and $g_b$, and optimize the rate--distortion objective with a dynamically adjusted trade-off parameter $\lambda_t$, where $t$ denotes the $t$-th epoch in the second stage:
\[
\mathcal{L}
=
\mathcal{L}_{\mathrm{rate}} + \lambda_t \mathcal{L}_{\mathrm{dist}}.
\]
We initialize $\lambda_0$ to a large value, $2^{25}$, so that Stage 2 first prioritizes preserving the Stage 1 distortion. 
Although this value appears large, its effective scale is reasonable due to the relative magnitudes of the rate and distortion losses, as discussed in Appendix~\ref{app:lambda_scale}. 
This initialization stabilizes training before rate pressure increases. A large initial distortion weight also improved compression performance in the experiments of \citet{vanrozendaal2020lossy}.
We then update $\lambda_t$ after each epoch according to the following rule:
\[
\lambda_{t+1}
=
\begin{cases}
\max(\gamma_{\downarrow}\lambda_t,\lambda_{\min}),
&
\text{if }
\mathcal{D}_{t}
\leq
\mathcal{D}_{\mathrm{ref}},
\\[4pt]
\min(\gamma_{\uparrow}\lambda_t,\lambda_{\max}),
&
\text{if }
\mathcal{D}_{\tau}
>
\mathcal{D}_{\mathrm{ref}}
\text{ for all }
\tau \in \{t-T+1,\ldots,t\},
\\[4pt]
\lambda_t,
&
\text{otherwise}.
\end{cases}
\]

Here $\gamma_{\downarrow}<1$ and $\gamma_{\uparrow}>1$ are multiplicative
update factors, $\lambda_{\min}$ and $\lambda_{\max}$ prevent the
distortion pressure from becoming too small or too large, and $T$ is a
patience window.

The update has three cases. 
If the model satisfies the lossless condition at the current epoch, we reduce $\lambda_t$ and encourage the compressor to further exploit the coding rate. 
As $\lambda_t$ decreases, the relative optimization pressure on the rate term increases, which usually cause the distortion to rise and push the model into the lossy region. 
In this case, we keep $\lambda_t$ unchanged for up to $T$ epochs, allowing the model to enter a recovery mode and reduce the distortion until it returns to the lossless region. 
If the model still fails to recover within $T$ epochs, we further increase $\lambda_t$ and put the optimization into a more relaxed recovery phase that prioritizes task preservation. The algorithmic illustration of the \textsc{PLLC} training procedure is provided in Appendix~\ref{app:pllc_training_algorithm}.

\section{Experiments}

In this section, we evaluate the proposed \textsc{PLLC} framework. 
We first introduce the controlled and real-world environments used for evaluation, and then report the performance of \textsc{PLLC} in terms of downstream task preservation and coding rate. 
We further analyze the progressive compression behavior of \textsc{PLLC}, providing an explanation based on the different loss landscapes of rate and distortion. 
To the best of our knowledge, this is the first analysis that explains the benefit of dynamic rate--distortion optimization from this perspective. 
Appendix~\ref{app:ablation_study} reports additional ablations, and Appendix~\ref{app:experimental_details} describes the training protocol.

\subsection{Datasets}
\label{subsec:datasets}

\renewcommand{\tabularxcolumn}[1]{m{#1}}
\newcolumntype{Y}{>{\raggedright\arraybackslash}X}
\newcolumntype{C}[1]{>{\centering\arraybackslash}m{#1}}
\newcolumntype{L}[1]{>{\raggedright\arraybackslash}m{#1}}

\begin{table*}[h]
\centering
\small
\setlength{\tabcolsep}{5pt}
\renewcommand{\arraystretch}{1.2}
\caption{Controlled and real-world datasets used for evaluating semantic compression. The rate lower bound is reported in bits per image.}
\label{tab:datasets}
\begin{tabularx}{\textwidth}{@{} 
C{0.15\textwidth} 
L{0.11\textwidth} 
Y 
C{0.13\textwidth} 
Y 
@{}}
\toprule
\textbf{Setting} 
& \textbf{Dataset} 
& \textbf{Task} 
& \textbf{Rate Lower Bound} 
& \textbf{Evaluation Regime} \\
\midrule

\multirow{15}{=}{\centering\textbf{Controlled Environment}}
& Pong-S
& Score-pair image classification
& 4
& \begin{itemize}[leftmargin=*, nosep]
    \item Task-irrelevant position variation
  \end{itemize} \\
\cmidrule(lr){2-5}

& Pong-SPB
& Score-pair, paddle, and ball image classification
& 13
& \begin{itemize}[leftmargin=*, nosep]
    \item Independent multi-task compression
    \item Task-irrelevant color variation
  \end{itemize} \\
\cmidrule(lr){2-5}

& Pong-SPC
& Score-pair, paddle, and color image classification
& 10
& \begin{itemize}[leftmargin=*, nosep]
    \item Dependency-aware multi-task compression
    \item Task-irrelevant ball-position variation
  \end{itemize} \\
\cmidrule(lr){2-5}

& Geo-4Seg
& 4-object semantic segmentation
& 10.925
& \begin{itemize}[leftmargin=*, nosep]
    \item Task-irrelevant color variation
  \end{itemize} \\
\cmidrule(lr){2-5}

& Geo-6Seg
& 6-object semantic segmentation
& 25.002
& \begin{itemize}[leftmargin=*, nosep]
    \item Unseen object-permutation generalization
    \item Task-irrelevant color variation
  \end{itemize} \\

\midrule

\multirow{3}{=}{\centering\textbf{Real-world Environment}}
& Caltech-101
& Image classification
& 6.039
& \begin{itemize}[leftmargin=*, nosep]
    \item Real-world classification compression
  \end{itemize} \\
\cmidrule(lr){2-5}

& Cityscapes
& Semantic segmentation
& --
& \begin{itemize}[leftmargin=*, nosep]
    \item Real-world dense semantic compression
  \end{itemize} \\

\bottomrule
\end{tabularx}
\vspace{-1.5em}
\end{table*}

The datasets are organized to evaluate increasingly complex semantic compression settings. 
The \emph{Task} column lists the downstream task or tasks included in each dataset, which define the semantic variable $S$, ranging from single-task image classification to multi-task classification and semantic segmentation. 
Modeling dependencies among task representations can improve joint coding efficiency~\citep{huang2026dependencies}. We include both independent and statistically dependent task variables to evaluate \textsc{PLLC} in each setting.
The \emph{Rate Lower Bound} column reports the entropy-based lower bound $H(S)$ in bits per image whenever it is computable. The bound $H(S)$ is derived under the task-lossless assumption that the task variable $S$ is recovered exactly. Under this condition, the gap between the achieved rate and $H(S)$ indicates how closely the codec approaches the lossless coding limit. If task performance degrades, the achieved rate must be interpreted alongside the task metric, since some of the rate savings may come from discarding task-relevant information.

The \emph{Evaluation Regime} column summarizes the purpose of each dataset, including task-irrelevant visual variations, dependency-aware multi-task compression, unseen object-permutation generalization, and real-world performance preservation under latent compression.

Appendix~\ref{app:controlled_environments} shows how we synthesize the Pong and Geo datasets in Table~\ref{tab:datasets} and provides sample images from each environment.
For each dataset, the appendix gives a derivation of the rate lower bound, first identifying the possible class labels or segmentation maps and their probabilities, then computing the entropy of that distribution in bits per image.
Appendix~\ref{app:real_world_environments} describes the two real-world tasks, explaining how empirical class frequencies yield a rate lower bound for Caltech-101 classification and why an exact bound is difficult to obtain for Cityscapes segmentation.

\subsection{Results}

\begin{table*}[t]
\centering
\small
\caption{Results on controlled-environment datasets. ``Reference'' is the original downstream task model, and ``Compressed'' is the same model with \textsc{PLLC} plugged into the latent space.}
\label{tab:controlled_env_results}
\renewcommand{\arraystretch}{1.12}
\begin{tabular}{@{}lllcccc@{}}
\toprule
\textbf{Dataset} 
& \textbf{Task type} 
& \textbf{Metric / subtask} 
& \multicolumn{2}{c}{\textbf{Performance}} 
& \multicolumn{2}{c}{\textbf{Rate}} \\
\cmidrule(lr){4-5}
\cmidrule(lr){6-7}
& & 
& \makecell{\textbf{Reference}\\\textbf{(\%)}} 
& \makecell{\textbf{Compressed}\\\textbf{(\%)}} 
& \makecell{\textbf{Lower bound}\\\textbf{(BPI)}} 
& \makecell{\textbf{Achieved}\\\textbf{(BPI)}} \\
\midrule

Pong-S 
& Single-task cls. 
& Score-pair Acc. 
& 100.00 
& 100.00 
& 4 
& 4.2602 \\

\midrule

\multirow{3}{*}{Pong-SPB} 
& \multirow{3}{*}{Multi-task cls.} 
& Score-pair Acc. 
& 100.00 
& 100.00 
& \multirow{3}{*}{13} 
& \multirow{3}{*}{14.9784} \\

\cmidrule(lr){3-5}

& 
& Paddle Acc. 
& 100.00 
& 100.00 
& 
& \\

\cmidrule(lr){3-5}

& 
& Ball Acc. 
& 100.00 
& 100.00 
& 
& \\

\midrule

\multirow{3}{*}{Pong-SPC} 
& \multirow{3}{*}{Multi-task cls.} 
& Score-pair Acc. 
& 100.00 
& 100.00 
& \multirow{3}{*}{10} 
& \multirow{3}{*}{12.2678} \\

\cmidrule(lr){3-5}

& 
& Paddle Acc. 
& 100.00 
& 100.00 
& 
& \\

\cmidrule(lr){3-5}

& 
& Color Acc. 
& 100.00 
& 100.00 
& 
& \\

\midrule

\multirow{2}{*}{Geo-4Seg} 
& \multirow{2}{*}{Segmentation} 
& mIoU 
& 100.00 
& 100.00 
& \multirow{2}{*}{10.925} 
& \multirow{2}{*}{14.2090} \\

\cmidrule(lr){3-5}

& 
& mAcc 
& 100.00 
& 100.00 
& 
& \\

\midrule

\multirow{2}{*}{Geo-6Seg} 
& \multirow{2}{*}{Segmentation} 
& mIoU 
& 99.85 
& 99.92 
& \multirow{2}{*}{25.002} 
& \multirow{2}{*}{34.7905} \\

\cmidrule(lr){3-5}

& 
& mAcc 
& 99.92 
& 99.96 
& 
& \\

\bottomrule
\end{tabular}
\end{table*}

\begin{table*}[t]
\centering
\small
\caption{Results on real-world datasets. ``Reference'' is the original downstream task model, and ``Compressed'' is the same model with \textsc{PLLC} plugged into the latent space.}
\label{tab:real_world_results}
\renewcommand{\arraystretch}{1.12}
\begin{tabular}{@{}lllcccc@{}}
\toprule
\textbf{Dataset} 
& \textbf{Task type} 
& \textbf{Metric} 
& \multicolumn{2}{c}{\textbf{Performance}} 
& \multicolumn{2}{c}{\textbf{Rate}} \\
\cmidrule(lr){4-5}
\cmidrule(lr){6-7}
& & 
& \makecell{\textbf{Reference}\\\textbf{(\%)}} 
& \makecell{\textbf{Compressed}\\\textbf{(\%)}} 
& \makecell{\textbf{Lower bound}\\\textbf{(BPI)}} 
& \makecell{\textbf{Achieved}\\\textbf{(BPI)}} \\
\midrule

Caltech-101
& Single-task cls.
& cls. Acc.
& 95.48
& 95.48
& 6.039
& 14.2518 \\

\midrule

\multirow{2}{*}{Cityscapes}
& \multirow{2}{*}{Single-task seg.}
& mIoU
& 50.73
& 51.18
& \multirow{2}{*}{--}
& \multirow{2}{*}{10592.0907} \\

\cmidrule(lr){3-5}

&
& mAcc
& 60.00
& 61.24
&
& \\

\bottomrule
\end{tabular}
\vspace{-1em}
\end{table*}

Unless otherwise specified, reported rates are entropy estimates from the learned rate estimator, not actual bitstream lengths. 
This measures closeness to the theoretical semantic lower bound without entropy-coding overhead. 
For actual coded-rate comparisons, we use the \texttt{BufferedRansEncoder} and \texttt{RansDecoder} from CompressAI~\citep{begaint2020compressai}.

\paragraph{Controlled environments.}
Table~\ref{tab:controlled_env_results} summarizes the results for all controlled-environment datasets. 
Across Pong-S, Pong-SPB, Pong-SPC, Geo-4Seg, and Geo-6Seg, \textsc{PLLC} fully preserves the reference task performance after being plugged into the task latent space, showing that the compressed code remains task-lossless for the semantics defined by each dataset.

Single-task learning is the standard setting in supervised vision, so we first evaluate \textsc{PLLC} under single-task semantic compression. 
Pong-S and Geo-4Seg evaluate image classification and semantic segmentation, respectively. 
On these datasets, \textsc{PLLC} maintains the task performance of the reference model while compressing the latent representation to $4.2602$ and $14.2090$ bits per image, compared with theoretical lower bounds of $4$ and $10.925$ bits per image. 
These results verify that \textsc{PLLC} can achieve lossless semantic compression for both category-level and dense semantic tasks.

Pong-SPB and Pong-SPC evaluate \textsc{PLLC} in multi-task classification settings, where a shared representation supports multiple task heads. 
Pong-SPB uses mutually independent task variables, while Pong-SPC uses statistically dependent task variables. 
As shown in Table~\ref{tab:controlled_env_results}, \textsc{PLLC} preserves all task performances in both settings, achieving $14.9784$ BPI on Pong-SPB and $12.2678$ BPI on Pong-SPC, compared with lower bounds of $13$ and $10$ BPI, respectively.

An important requirement of semantic compression is that compressing the latent representation should not remove the task model's generalization ability. 
Geo-6Seg evaluates this requirement under a controlled segmentation setting. 
In this dataset, the training and testing sets contain mutually exclusive object permutations, and their union is still only a subset of all possible permutations, making the setting closer to real-world data where not all semantic configurations can be observed. The results show that \textsc{PLLC} maintains the reference segmentation performance, indicating that the compressed latent space preserves the ability to generalize to unseen segmentation maps. At the same time, \textsc{PLLC} compresses the latent representation to $34.7905$ bits per image, compared with the theoretical lower bound of $25.002$ bits per image.

As the Geo-6Seg reference model is not task-lossless, the rate at which \textsc{PLLC} preserves its segmentation performance is more informative here than the gap to the exact-recovery bound. Even so, this gap is larger on Geo-6Seg than in the previous controlled environments, suggesting more room to improve compression in more complicated settings.

\paragraph{Real-world environments.}
Table~\ref{tab:real_world_results} summarizes the results on all real-world datasets. For both classification and semantic segmentation, inserting \textsc{PLLC} fully preserves downstream-task performance while compressing the task latent representation into a compact semantic code.

On Caltech-101, \textsc{PLLC} achieves $14.2518$ BPI while preserving the reference classification performance. 
On Cityscapes, \textsc{PLLC} achieves $10592.0907$ BPI and slightly improves over the reference segmentation performance. 
This is consistent with the progressive compression process: the rate penalty is strengthened only when the compressed model matches or exceeds the reference performance, and otherwise shifts back toward task preservation. 
For real-world classification, label entropy provides a lower-bound reference under the dataset distribution; for real-world segmentation, the semantic lower bound is unknown because the output is a high-dimensional structured map with an unavailable full distribution. 
These results show that \textsc{PLLC} finds compact semantic codes without degrading downstream-task performance in real-world scenarios.

Figure~\ref{fig:compare_with_jpeg} in Appendix~\ref{app:compare_with_jpeg} presents a rate--distortion comparison on Cityscapes with
JPEG~\citep{wallace1991jpeg} and JPEG-2000~\citep{taubman2002jpeg2000}, which use hand-designed transforms to compress RGB images for reconstruction.
\textsc{PLLC} learns to compress the segmentation model's latent representation by balancing coding rate against segmentation loss.
This comparison motivates a task-guided rate–distortion objective for latent compression, since the information a lossy RGB codec retains for image reconstruction can differ from what the model needs for accurate segmentation.

\subsection{Analysis}

\begin{figure}[t]
    \centering
    \includegraphics[width=\linewidth, height=0.6\textheight, keepaspectratio]{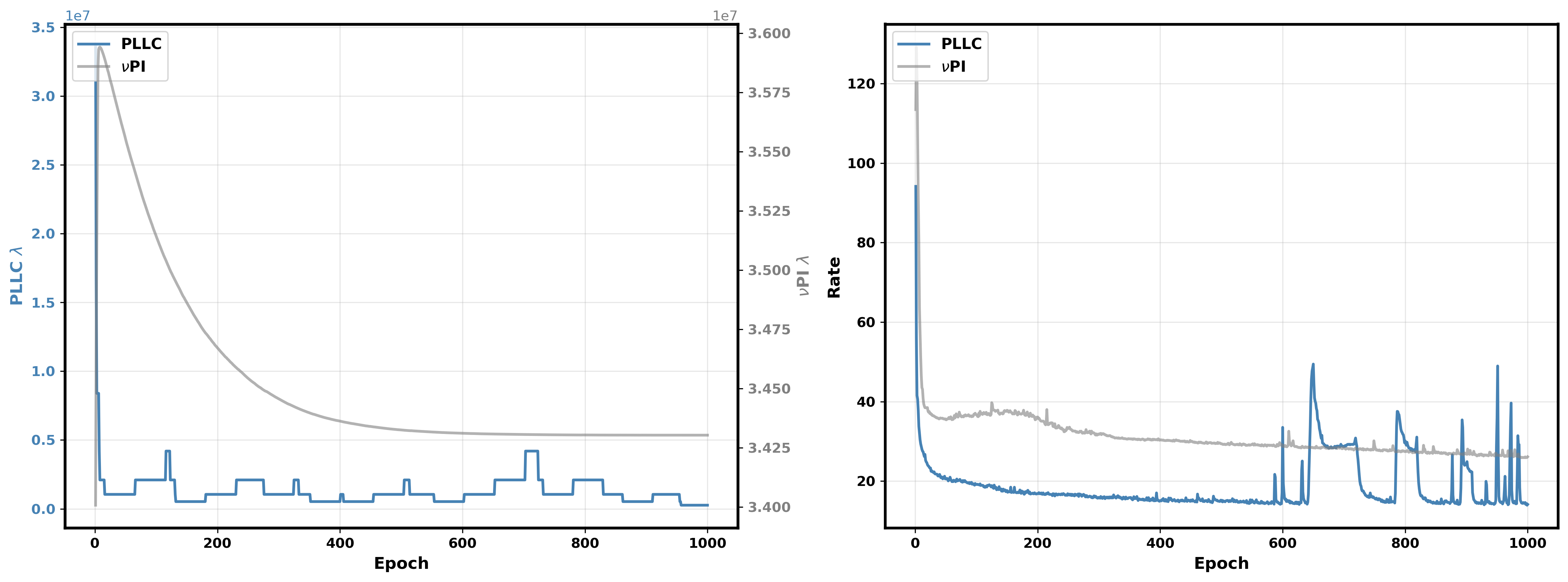}
    \caption{Comparison between \textsc{PLLC} and $\nu$PI for epoch-wise $\lambda$ updates and rate convergence. \textsc{PLLC} drives $\lambda$ toward the lossless--lossy boundary and achieves a lower training rate, while $\nu$PI remains near its initial $\lambda$ range and converges to a higher rate.}
    \label{fig:nupi_comparison}
    \vspace{-1em}
\end{figure}

Figure~\ref{fig:nupi_comparison} compares the progressive update in \textsc{PLLC} with $\nu$PI~\citep{sohrabi2024pi} under the same epoch-wise multiplier update setting. 
Although $\nu$PI stabilizes multiplier dynamics using PI-control terms, its update depends on proportional, integral, and historical error terms, making the $\lambda$ trajectory sensitive to hyperparameters and slow to decrease after an initial increase. 
As a result, $\nu$PI stays close to its initial range and does not reach sufficiently low lossless values. 
In contrast, \textsc{PLLC} updates $\lambda$ directly from the task-lossless condition, decreasing it when the model remains lossless and increasing it only after sustained lossy epochs. 
Both methods achieve lossless performance, but \textsc{PLLC} converges to a lower training rate and achieves $14.2090$ BPI on the test set, compared with $25.143$ BPI for $\nu$PI.


We provide an ablation of the two-stage training strategy in Appendix~\ref{app:two_stage_ablation}. 
As shown in Table~\ref{tab:two_stage_ablation}, starting hysteretic progressive optimization before the quantized latent space becomes task-lossless causes the rate and task-distortion penalties to compete from the beginning, preventing both lossless performance and a low coding rate. 
The full two-stage training avoids this by first learning a task-lossless quantized latent space and then increasing the rate penalty under the lossless constraint.

\begin{table}[t]
\centering
\small
\caption{Analysis of progressive and fixed-$\lambda$ training on Pong-S and Geo-4Seg.
For each dataset, all runs start from the same task-lossless Stage~1 checkpoint.
We call a value of $\lambda$ \emph{feasible} if at least one checkpoint reached at that value during progressive training preserves reference task performance, satisfying $\mathcal{D}_t \leq \mathcal{D}_{\mathrm{ref}}$.
The two baselines hold $\lambda$ fixed throughout Stage~2 at the largest and smallest feasible values observed for that dataset.}
\label{tab:dynamic_lambda_analysis}
\begin{tabular}{lcc@{\hspace{1.2cm}}lcc}
\toprule
\multicolumn{3}{c}{\textbf{Pong-S}} 
& \multicolumn{3}{c}{\textbf{Geo-4Seg}} \\
\cmidrule(lr){1-3}
\cmidrule(lr){4-6}
\textbf{Method} 
& \textbf{Acc. (\%)} 
& \textbf{Rate (BPI)} 
& \textbf{Method} 
& \textbf{mIoU (\%)} 
& \textbf{Rate (BPI)} \\
\midrule

PLLC 
& 100.00 
& 4.2602 
& PLLC 
& 100.00 
& 14.2090 \\

$\lambda = 2^{25}$ 
& 100.00 
& 10.8351 
& $\lambda = 2^{25}$ 
& 100.00 
& 22.8655 \\

$\lambda = 2^{2}$ 
& 68.75 
& 5.0546 
& $\lambda = 2^{19}$ 
& 91.10 
& 34.3241 \\

\bottomrule
\end{tabular}
\vspace{-1em}
\end{table}

Table~\ref{tab:dynamic_lambda_analysis} shows that task performance at a feasible $\lambda$ depends on how that value is reached.
Holding the largest feasible $\lambda$ fixed gives task distortion greater weight, preserving reference performance at a higher coding rate.
Holding the smallest feasible $\lambda$ fixed from the start of Stage~2 puts immediate pressure on rate reduction, and task performance degrades on both datasets.
\textsc{PLLC} lowers $\lambda$ when the task-lossless criterion is met, allowing the latent representation to adapt as rate pressure increases.
This schedule preserves reference task performance on both Pong-S and Geo-4Seg at lower rates than either fixed-$\lambda$ baseline.

We also analyze the effect of the initial $\lambda$ in Appendix~\ref{app:initial_lambda_analysis}. 
As shown in Table~\ref{tab:initial_lambda_analysis}, starting from a sufficiently large $\lambda$ is important for stable progressive training: it keeps the compressed latent space task-lossless at the beginning, whereas a too-small initial $\lambda$ can lead to an early lossy state that is difficult to recover from.

We provide a representation-space plug-in analysis in Appendix~\ref{app:plug_in_analysis}. 
As shown in Table~\ref{tab:plug_in_analysis_table} and Figure~\ref{fig:plug_in_analysis_figure}, inserting \textsc{PLLC} into the task latent space leads to faster convergence and a lower final rate than inserting it into the input RGB space. 
This suggests that the task latent space is more compression-friendly because the task encoder has already removed many task-irrelevant variations.

\vspace{-1em}

\section{Conclusion}



Classical compression theory evaluates a code by its distance to an information-theoretic limit, but this form of rate verification is difficult to apply directly to learned compression on natural images because the underlying source entropy is generally unknown. In this paper, we proposed a step toward restoring this rate-verification paradigm. Rather than attempting to compute the entropy of natural images directly, we constructed a series of deliberately simple controlled visual environments whose task-relevant semantic entropy is computable by construction. These environments provide testbeds in which learned compressors can be evaluated not only by relative performance, but also by their distance to a known semantic rate lower bound.

Within this methodology, we proposed {\it Progressive Lossless Latent Compression} (PLLC), a unified latent-space compression method that first learns a task-lossless quantized bottleneck and then progressively strengthens rate regularization while preserving downstream performance. Across controlled classification and segmentation environments, PLLC preserves the reference task performance and approaches the corresponding semantic entropy lower bounds. In the real-world experiments, PLLC compresses the task latents while matching the reference classification accuracy on Caltech-101 and slightly improving semantic segmentation performance on Cityscapes.

The controlled environments studied here are intentionally simple and should be viewed as an initial step rather than a substitute for natural-image distributions. A key future direction is to construct progressively richer rate-verifiable environments that retain computable semantic lower bounds while incorporating more realistic visual statistics, compositional structure, temporal dynamics, continuous variation, and long-tail semantic dependencies. Building such a hierarchy of verifiable environments may eventually bridge the gap between analytically tractable synthetic settings and the complexity of real-world data, enabling learned compression methods to be evaluated by how closely they approach information-theoretic limits even in increasingly realistic domains.

\bibliographystyle{plainnat}
\bibliography{references}


\newpage

\appendix
\raggedbottom

\section{Controlled Environment}
\label{app:controlled_environments}

The Pong-series datasets are synthesized from Atari-style table-tennis game~\citep{bellemare2013arcade}, and the Geo-series datasets are synthesized using BlenderProc~\citep{denninger2020blenderproc}. 
Any uniquely decodable code that recovers the discrete task variable $S$ exactly requires at least $H(S)$ bits per image on average~\citep{cover2006elements}. We use this exact-recovery bound as the reference rate for the controlled datasets.
For classification tasks, this variable is the class label or the joint label tuple. 
For segmentation tasks, we make the lower bound computable by constructing a finite set of unique segmentation maps; each unique segmentation map is treated as one semantic outcome. 
Thus, the semantic lower bound is computed as
\[
\mathcal{R}_{\mathrm{lower\text{-}bound}} = H(S) = - \sum_s p(s)\log_2 p(s),
\]
where $S$ denotes the semantic variable and $p(s)$ is the empirical probability of semantic outcome $s$. Note that the bound above assumes exact recovery of the task variable $S$ for every image. Only under this condition does the gap between the achieved rate and $H(S)$ measure how closely the compressor approaches the task-lossless limit. If task performance degrades, some of the rate savings may come from discarding task-relevant information, so the achieved rate must be interpreted alongside the corresponding accuracy or mIoU.

All rate lower bounds are reported in bits per image.

\textbf{Pong-S.} 
Pong-S is a single-task image classification dataset where the task is score-pair classification. 
The dataset contains $3{,}200$ samples in total, with $2{,}560$ samples for training and $640$ samples for testing. 
The semantic variable is the score pair shown at the top of the image. 
There are $16$ uniformly distributed score-pair classes, so the entropy of the semantic variable is $H(S) = \log_2 16 = 4$
where $S$ denotes the score-pair variable. 
Thus, the information-theoretic rate lower bound is $4$ bits per image. 
This dataset evaluates semantic compression under task-irrelevant position variations of the paddles and ball.

\begin{figure}[H]
    \centering
    \includegraphics[width=0.8\linewidth]{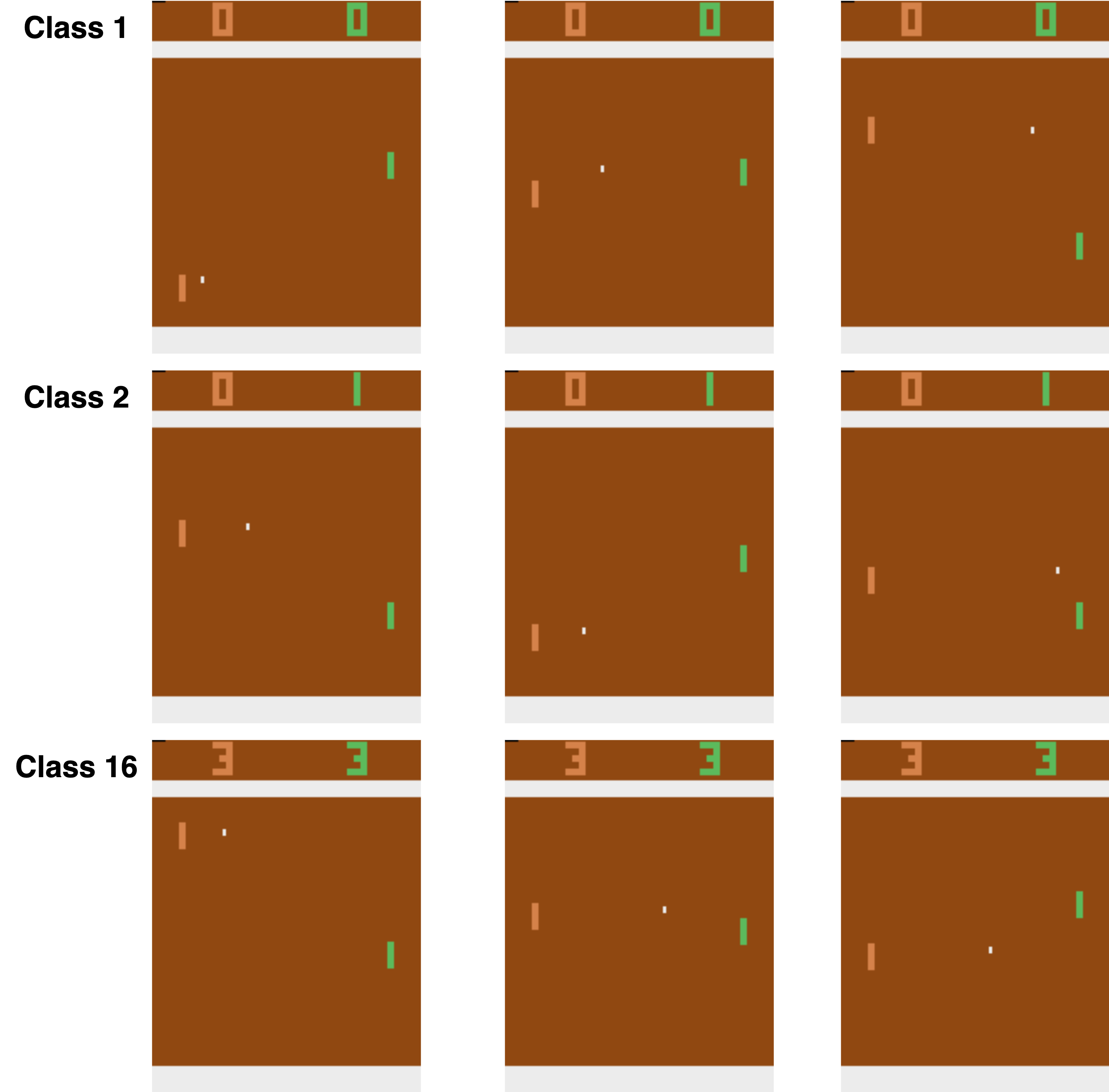}
    \caption{Pong-S: Score-pair image classification with a lower-bound rate of $4$ bits per image.}
    \label{fig:pong_s}
\end{figure}

\noindent\begin{minipage}{\linewidth}
\textbf{Pong-SPB.}
Pong-SPB is a multi-task image classification dataset with score-pair, paddle-location, and ball-location classification tasks. 
The dataset contains $40{,}960$ samples in total, with $32{,}768$ samples for training and $8{,}192$ samples for testing. 
The semantic variable is the joint label tuple of the three tasks. 
The score-pair, paddle-location, and ball-location variables have $16$, $16$, and $32$ uniformly distributed classes, respectively. 
Since these task variables are constructed to be mutually independent, the entropy of the joint semantic variable decomposes as $H(S,P,B) = H(S) + H(P) + H(B)$
where $S$, $P$, and $B$ denote the score-pair, paddle-location, and ball-location variables. 
Therefore, the information-theoretic rate lower bound is $\log_2 16 + \log_2 16 + \log_2 32 = 4 + 4 + 5 = 13$ bits per image. 
This dataset evaluates whether \textsc{PLLC} can compress independent multi-task semantics while ignoring task-irrelevant color variation.

\begin{figure}[H]
    \centering
    \includegraphics[width=\linewidth,height=0.73\textheight,keepaspectratio]{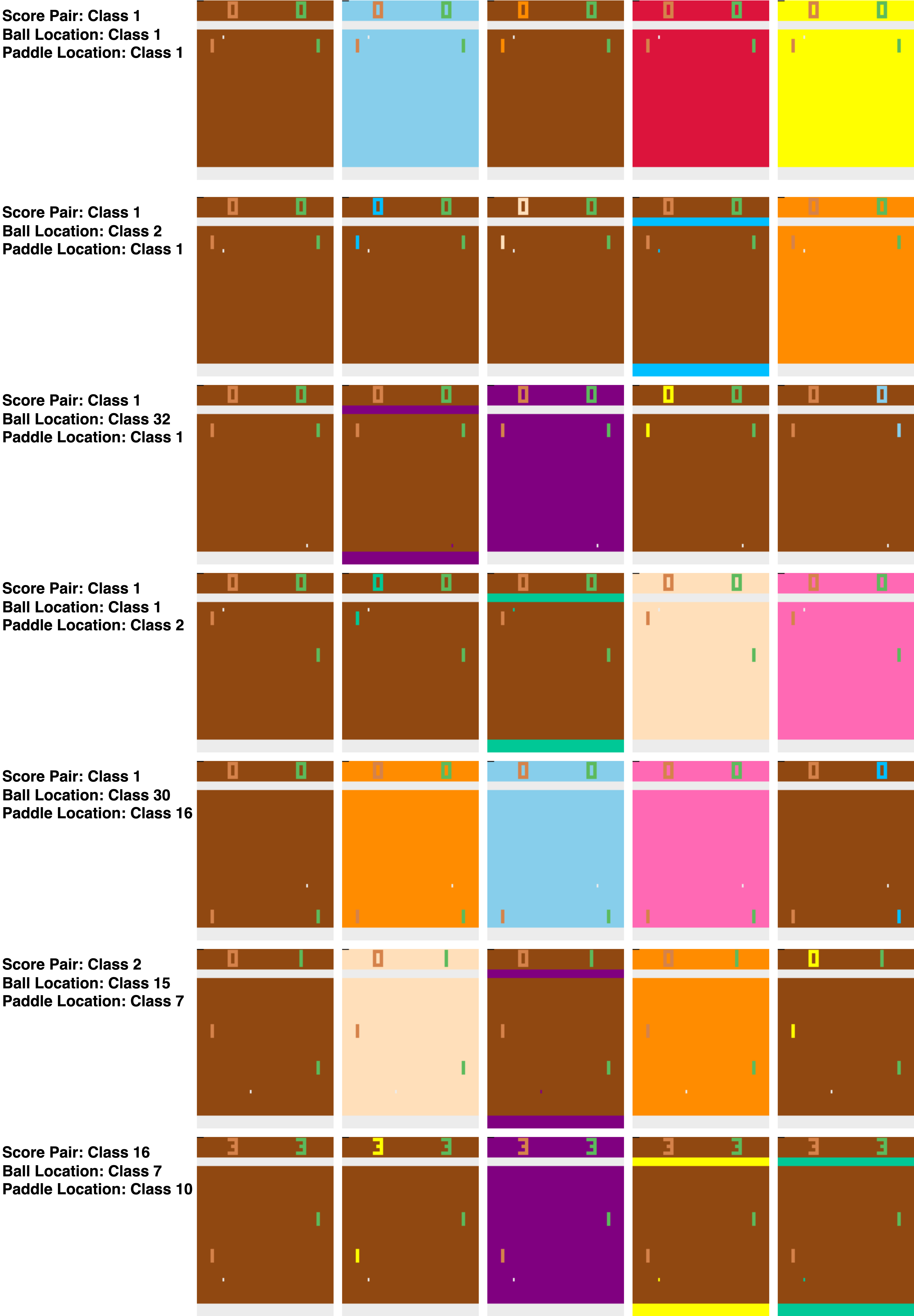}
    \caption{Pong-SPB: Multi-task image classification over score pair, paddle location, and ball location, where the tasks are mutually independent and have a combined lower-bound rate of $13$ bits per image.}
    \label{fig:pong_spb}
\end{figure}
\end{minipage}\par

\noindent\begin{minipage}{\linewidth}
\textbf{Pong-SPC.} 
Pong-SPC is a multi-task image classification dataset with score-pair, paddle-location, and background-color classification tasks. 
The dataset contains $5{,}120$ samples in total, with $4{,}096$ samples for training and $1{,}024$ samples for testing. 
Unlike Pong-SPB, the task variables are statistically dependent. 
The semantic variable is the joint label tuple of the three tasks. 
The score-pair and paddle-location variables each have $16$ uniformly distributed classes, while the background-color variable has $8$ possible classes. 
However, color is dependent on the score pair: given a score pair, only $4$ colors are possible. 
Therefore, the joint entropy decomposes as $H(S,P,C) = H(S) + H(P) + H(C \mid S)$
where $S$, $P$, and $C$ denote the score-pair, paddle-location, and background-color variables. 
The information-theoretic rate lower bound is therefore $\log_2 16 + \log_2 16 + \log_2 4 = 4 + 4 + 2 = 10$ bits per image. 
This dataset evaluates dependency-aware multi-task compression, where the method should exploit shared information among tasks rather than encode each task independently.

\begin{figure}[H]
    \centering
    \includegraphics[width=\linewidth,height=0.70\textheight,keepaspectratio]{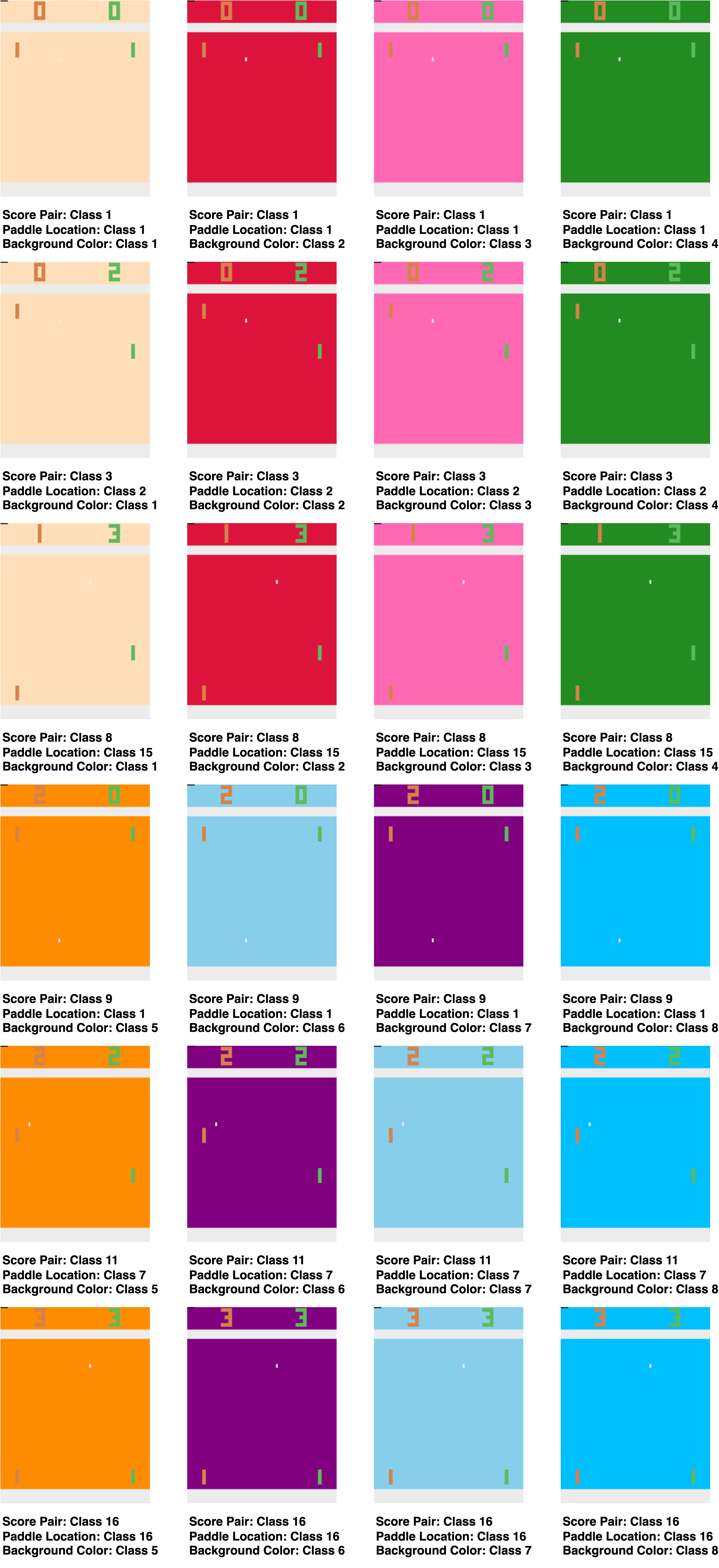}
    \caption{Pong-SPC: Multi-task image classification over score pair, paddle location, and background color, where the tasks are mutually dependent and have a combined lower-bound rate of $10$ bits per image.}
    \label{fig:pong_spc}
\end{figure}
\end{minipage}\par

\begin{samepage}
\textbf{Geo-4Seg.} 
Geo-4Seg is a single-task semantic segmentation dataset synthesized with four permuting objects. 
The dataset contains $11{,}664$ samples in total, with $9{,}720$ samples for training and $1{,}944$ samples for testing. 
The semantic variable is the segmentation map. 
During synthesis, the dataset contains $1{,}944$ unique segmentation maps, and these maps are uniformly distributed. 
Therefore, the entropy of the semantic variable is $H(M) = \log_2 1944 \approx 10.925$
where $M$ denotes the segmentation map. 
Thus, the information-theoretic rate lower bound is $10.925$ bits per image. 
All test-set object permutations are covered by the training set, while object colors provide task-irrelevant visual variation.
\par\end{samepage}

\begin{figure}[H]
    \centering
    \includegraphics[width=\linewidth]{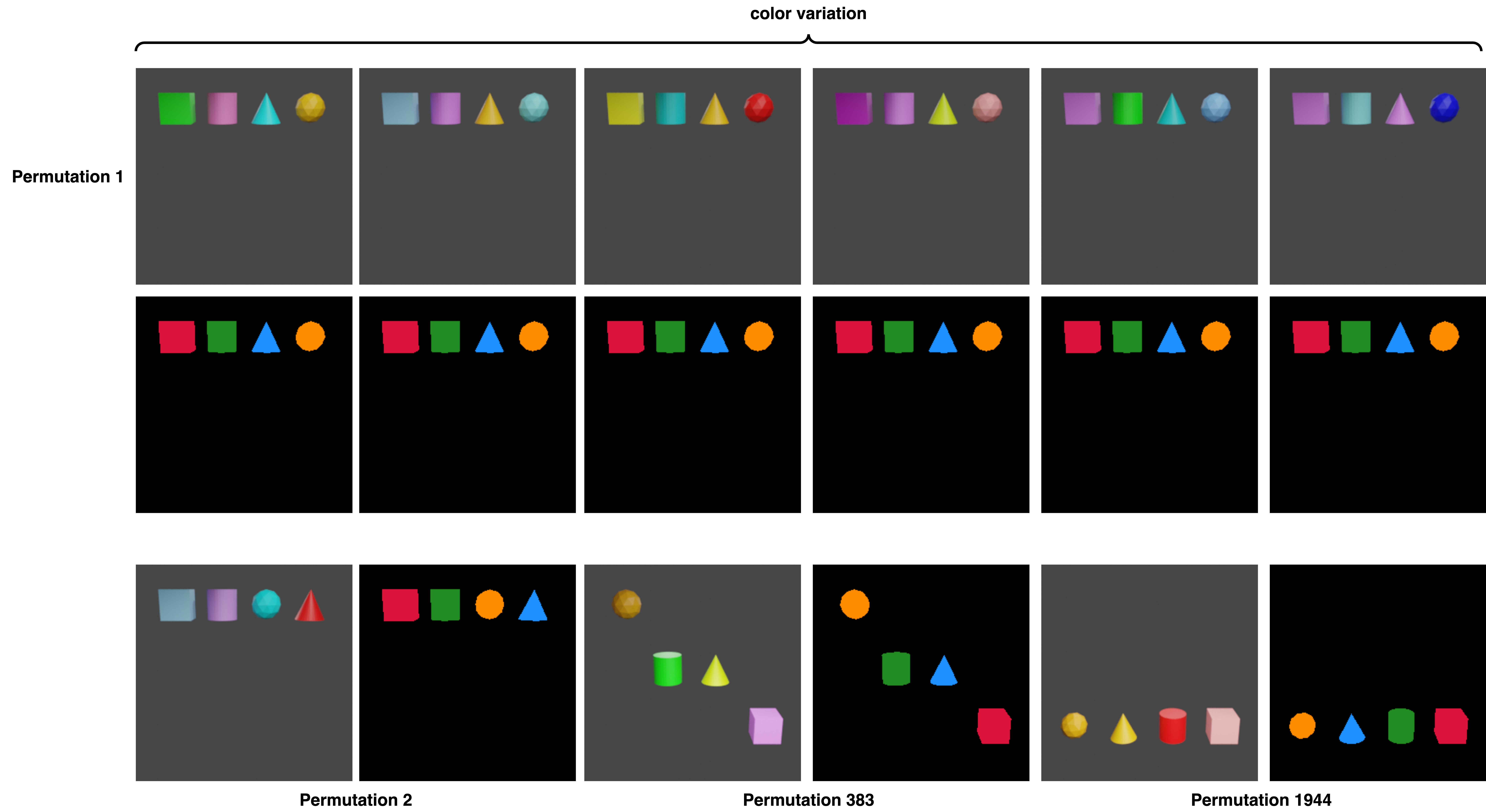}
    \caption{Geo-4Seg: Semantic segmentation with a lower-bound rate of $10.925$ bits per image.}
    \label{fig:geo4seg}
\end{figure}

\textbf{Geo-6Seg.} 
Geo-6Seg is a single-task semantic segmentation dataset synthesized with six permuting objects. 
The dataset contains $46{,}656$ samples in total, with $41{,}991$ samples for training and $4{,}665$ samples for testing. 
The semantic variable is again the segmentation map, but the training and test sets contain mutually exclusive object permutations. 
During synthesis, there are $6! \times 6^6 = 33{,}592{,}320$ possible object permutations, each corresponding to one unique segmentation map, and these maps are uniformly distributed under the generation process. 
Therefore, the entropy of the semantic variable is $H(M) = \log_2 (6! \times 6^6) = \log_2 33{,}592{,}320 \approx 25.002$
where $M$ denotes the segmentation map. 
Thus, the information-theoretic rate lower bound is $25.002$ bits per image. 
This dataset evaluates whether compressing the latent space preserves the task model's ability to generalize to unseen object permutations.

\begin{figure}[H]
    \centering
    \includegraphics[width=\linewidth]{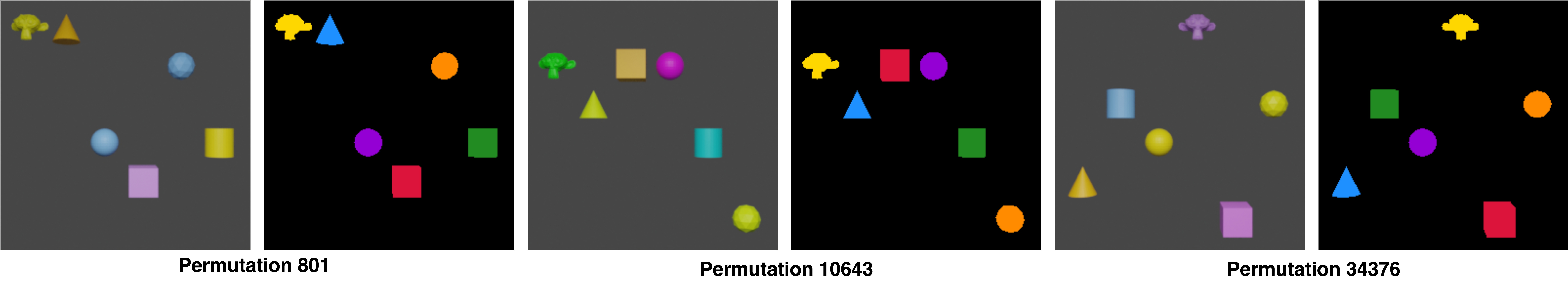}
    \caption{Geo-6Seg: Semantic segmentation with a lower-bound rate of $25.002$ bits per image.}
    \label{fig:geo6seg}
\end{figure}

\section{Real-World Environment}
\label{app:real_world_environments}

\begin{samepage}
\textbf{Caltech-101.} 
Caltech-101 is used for real-world image classification. 
To compute the rate lower-bound reference, we use the empirical class distribution of the dataset. 
Specifically, each image class is treated as one semantic outcome, and the lower bound is calculated as the entropy of the class distribution $H(S) = -\sum_s p(s)\log_2 p(s)$
where $p(s)$ is the empirical probability of class $s$. 
This gives a lower bound of $6.039$ bits per image. 
We evaluate whether \textsc{PLLC} preserves classification performance while reducing the latent coding rate. Here again, the empirical rate lower bound is required to recover every ground-truth class label correctly. Only at $100\%$ classification accuracy does the gap to this bound measure how closely a codec approaches the lossless limit.
\par\end{samepage}

\textbf{Cityscapes} 
We also evaluate \textsc{PLLC} on Cityscpaes semantic segmentation dataset. 
The semantic variable is the structured segmentation output. 
Unlike controlled segmentation datasets, the exact semantic lower bound is difficult to compute because the output space is large, structured, and naturally variable. 
Therefore, we evaluate this setting by measuring whether \textsc{PLLC} preserves segmentation performance while achieving a lower latent coding rate.

\section{Training Algorithm for \textsc{PLLC}}
\label{app:pllc_training_algorithm}

\begin{algorithm}[H]
\caption{Training procedure of \textsc{PLLC}}
\label{alg:pllc_training}
\small
\begin{algorithmic}[1]
\Require
Pre-trained task encoder $f$ and task head $h$;
training set $\mathcal{D}$;
reference distortion $\mathcal{D}_{\mathrm{ref}}$;
initial multiplier $\lambda_0$;
bounds $\lambda_{\min}, \lambda_{\max}$;
update factors $\gamma_{\downarrow}<1$, $\gamma_{\uparrow}>1$;
patience window $T$.
\State Initialize the forward transform $g_f$ and backward transform $g_b$.
\Statex

\State \textbf{Stage 1: Latent Quantization Adaptation (LQA)}
\State Instantiate $Q$ as rounding quantization: $\bar{y}=\lfloor g_f(e) \rceil$.
\For{each Stage 1 training epoch}
    \For{each minibatch $(x,s^\star)$}
        \State Extract task latent representation: $e=f(x)$.
        \State Compress and reconstruct the latent representation: $y=g_f(e), \qquad \bar{y}=\lfloor y \rceil, \qquad \bar{e}=g_b(\bar{y}).$
        \State Predict task output: $\bar{s}=h(\bar{e})$.
        \State Compute distortion loss $\mathcal{L}_{\mathrm{dist}}(\bar{s},s^\star)$.
        \State Update $g_f$, and $g_b$ using $\mathcal{L}=\mathcal{L}_{\mathrm{dist}}.$
    \EndFor
    \State Evaluate epoch-level distortion $\mathcal{D}$.
    \If{$\mathcal{D}\leq \mathcal{D}_{\mathrm{ref}}$}
        \State Save the Stage 1 checkpoint and proceed to Stage 2.
    \EndIf
\EndFor
\Statex

\State \textbf{Stage 2: Hysteretic Progressive Optimization (HyPO)}
\State Initialize from the Stage 1 checkpoint.
\State Instantiate $Q$ with DCAE, including rounding quantization and the entropy model.
\State Set $\lambda \leftarrow \lambda_0$.
\For{each Stage 2 training epoch $t$}
    \For{each minibatch $(x,s^\star)$}
        \State Extract task latent representation: $e=f(x)$.
        \State Apply the full compression module: $y=g_f(e), \qquad \bar{y}=Q(y), \qquad \bar{e}=g_b(\bar{y}).$
        \State Predict task output: $\bar{s}=h(\bar{e})$.
        \State Estimate rate loss $\mathcal{L}_{\mathrm{rate}}$ using the entropy model in $Q$.
        \State Compute distortion loss $\mathcal{L}_{\mathrm{dist}}(\bar{s},s^\star)$.
        \State Update the full compression module $g_f$, $Q$, and $g_b$ using $\mathcal{L} = \mathcal{L}_{\mathrm{rate}} + \lambda \mathcal{L}_{\mathrm{dist}}.$
    \EndFor
    \State Evaluate epoch-level distortion $\mathcal{D}_t$.
    \If{$\mathcal{D}_t \leq \mathcal{D}_{\mathrm{ref}}$}
        \State Increase effective rate pressure: $\lambda \leftarrow \max(\gamma_{\downarrow}\lambda,\lambda_{\min}).$
    \ElsIf{$\mathcal{D}_{\tau}>\mathcal{D}_{\mathrm{ref}}$ for all $\tau\in\{t-T+1,\ldots,t\}$}
        \State Increase distortion pressure: $\lambda \leftarrow \min(\gamma_{\uparrow}\lambda,\lambda_{\max}).$
    \Else
        \State Keep $\lambda$ unchanged.
    \EndIf
\EndFor
\end{algorithmic}
\end{algorithm}

\section{Ablation Study}
\label{app:ablation_study}

\subsection{Two-stage training ablation}
\label{app:two_stage_ablation}

Table~\ref{tab:two_stage_ablation} shows the importance of the proposed two-stage training strategy.
Without the first-stage adaptive learning, the model starts progressive rate--distortion training before the quantized latent space becomes task-lossless.
In this case, the rate penalty and task-distortion penalty compete from the beginning, making it difficult for the model to first discover a discrete latent representation that preserves the downstream task performance.
As a result, the model fails to achieve both lossless performance and a low coding rate. In contrast, the full two-stage training first learns a task-lossless quantized latent space and then progressively increases the rate penalty under the lossless constraint, leading to better lossless compression.

\begin{table}[H]
\centering
\small
\caption{Ablation study on the Geo-4Seg dataset. The comparison shows the importance of the proposed two-stage learning strategy, consisting of Latent Quantization Adaptation (LQA) and Hysteretic Progressive Optimization (HyPO), for maintaining lossless segmentation performance while reducing the coding rate.}
\label{tab:two_stage_ablation}
\begin{tabular}{lccc}
\toprule
\textbf{Method} 
& \textbf{mIoU (\%)} 
& \textbf{mAcc (\%)} 
& \textbf{BPI} \\
\midrule
HyPO 
& 92.12 
& 94.11 
& 35.5786 \\
LQA + HyPO 
& 100.00 
& 100.00 
& 14.2090 \\
\bottomrule
\end{tabular}
\end{table}

\subsection{Selection of Initial $\lambda_0$}
\label{app:initial_lambda_analysis}

Table~\ref{tab:initial_lambda_analysis} analyzes the effect of the initial $\lambda$ in progressive rate--distortion training.
Starting from a sufficiently large $\lambda$ provides enough task-distortion penalty for the compressed latent space to remain lossless at the beginning of progressive training, after which the scheduler can gradually increase rate pressure and approach the lower bound.
When the initial $\lambda$ is too small, the model starts from a lossy state because the task-distortion penalty is insufficient.
Although the scheduler later increases $\lambda$, the model has difficulty recovering task-lossless performance, and the resulting rate is also less favorable.
This shows that a proper initial $\lambda$ is important for stable lossless compression.

\begin{table}[H]
\centering
\small
\caption{Analysis of the initial $\lambda$ value in progressive rate--distortion training.}
\label{tab:initial_lambda_analysis}
\begin{tabular}{lccc}
\toprule
\textbf{Method} 
& \textbf{mIoU (\%)} 
& \textbf{mAcc (\%)} 
& \textbf{BPI} \\
\midrule
$\lambda_{0} = 2^{25}$ 
& 100.00 
& 100.00 
& 14.2090 \\
$\lambda_{0} = 2^{15}$ 
& 99.98 
& 99.99 
& 19.6988 \\
\bottomrule
\end{tabular}
\end{table}

\subsection{Representation-Space Plug-In Analysis}
\label{app:plug_in_analysis}

\begin{figure}[H]
    \centering
    \includegraphics[width=0.90\linewidth]{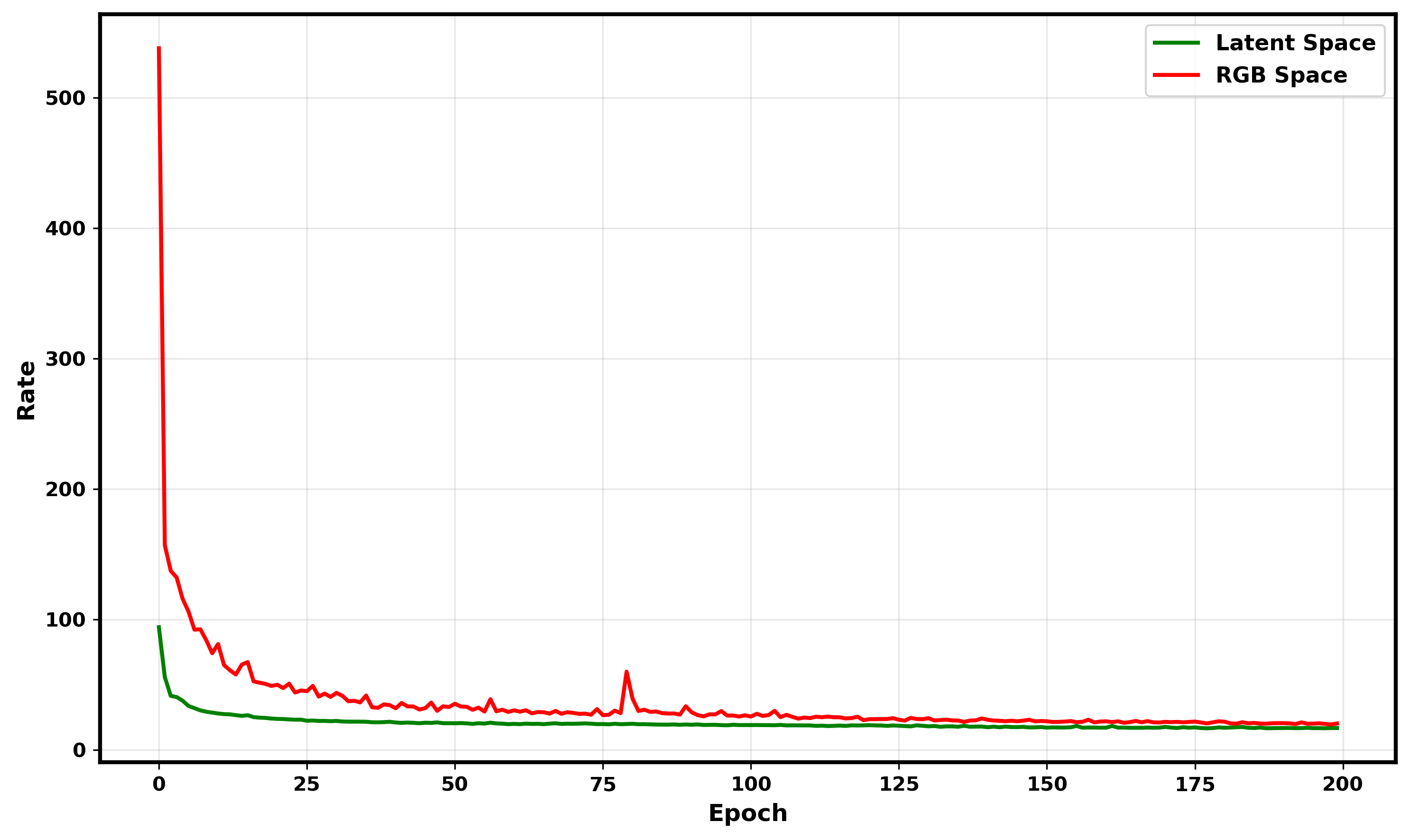}
    \caption{Convergence comparison of \textsc{PLLC} when plugged into different representation spaces.}
    \label{fig:plug_in_analysis_figure}
\end{figure}

Table~\ref{tab:plug_in_analysis_table} and Figure~\ref{fig:plug_in_analysis_figure} compare inserting \textsc{PLLC} at the RGB input and at the segmentation encoder's output.
A task encoder can discard input variations that are irrelevant for prediction~\citep{achille2018emergence}. Visual features learned through self-supervision, for example, can support image recognition~\citep{assran2023ijepa,oquab2023dinov2} and reveal object boundaries~\citep{caron2021emerging}.
In our experiment, both placements preserve segmentation performance. Compressing the encoder output converges faster and reaches a lower coding rate.

\begin{table}[H]
\centering
\small
\caption{Analysis of \textsc{PLLC} as a plug-in compression module at different representation spaces.}
\label{tab:plug_in_analysis_table}
\begin{tabular}{lccc}
\toprule
\textbf{Method} 
& \textbf{mIoU (\%)} 
& \textbf{mAcc (\%)} 
& \textbf{BPI} \\
\midrule
Latent Space 
& 100.00 
& 100.00 
& 14.2090 \\
RGB Space 
& 100.00 
& 100.00 
& 16.7769 \\
\bottomrule
\end{tabular}
\end{table}

\subsection{Comparison with RGB-Space Lossy Compression}
\label{app:compare_with_jpeg}

On Cityscapes, we compare \textsc{PLLC} with RGB-space lossy compression methods to examine how conventional rate--distortion trade-offs affect segmentation performance.
JPEG and JPEG-2000 reduce the coding rate by introducing pixel-space distortion, which can alter task-relevant visual cues before the image is forwarded to the fixed task model. 
Thus, this comparison is not intended as a fully fair task-optimized baseline, but rather motivates the need for task-aware semantic compression. 
Unlike RGB-space lossy image compression, \textsc{PLLC} compresses the task latent representation and is optimized directly to preserve downstream performance.

\begin{figure}[!htbp]
    \centering
    \includegraphics[width=0.90\linewidth]{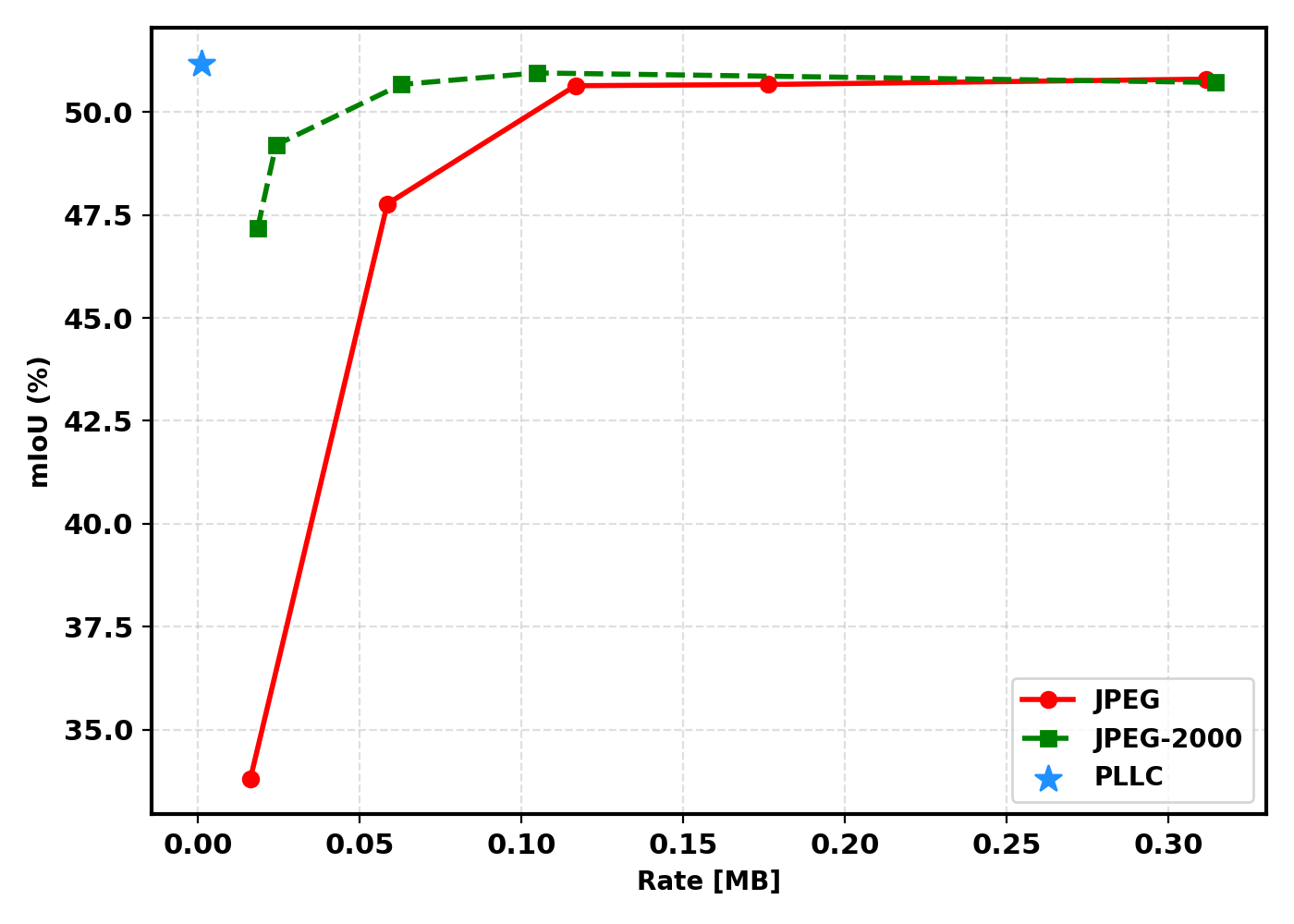}
    \caption{Rate--distortion comparison of \textsc{PLLC}, JPEG, and JPEG-2000 on Cityscapes, with rates measured from the encoded bitstreams.}
    \label{fig:compare_with_jpeg}
\end{figure}

\section{Experimental Details}
\label{app:experimental_details}

\subsection{Common Training Protocol}
\label{app:common_training_protocol}

For all experiments, we follow the two-stage training procedure described in Section~\ref{subsec:progressive_rate_distortion_optimization}. 
We start from a pre-trained task model and plug the proposed latent compression module into the selected latent representation. 
Following the notation in Section~\ref{subsec:latent_compression_framework}, the inserted module contains the forward transform $g_a$, quantization module $Q$, reconstruction transform $g_s$, and, in the second stage, an entropy model for rate estimation. 
All experiments are conducted on a single NVIDIA L40 GPU with 48GB of memory. 
We use the Adam optimizer~\citep{kingma2014adam} and apply gradient clipping with maximum norm $1.0$.

The total training time depends on dataset scale. 
For small datasets such as Pong-S and Pong-SPC, Latent Quantization Adaptation takes about $30$ minutes and Hysteretic Progressive Optimization (HyPO) takes about $2$ hours. For medium-scale datasets such as Geo-4Seg, Caltech-101, and Cityscapes, the two stages take about $3.5$ hours and $18$ hours, respectively. For the large-scale dataset Geo-6Seg, the two stages take about $4$ hours and $48$ hours, respectively.

\paragraph{Stage 1: Latent Quantization Adaptation.}
In the first stage, we train the latent compression module without the entropy model. 
Specifically, $Q$ is instantiated as rounding quantization, and the model only optimizes the distortion loss $\mathcal{L}_{\mathrm{dist}}$. 
This stage adapts the compressed latent representation to the downstream task before any rate pressure is applied. 
The goal is to reach the generalized lossless condition, i.e., the compressed model achieves no worse task distortion than the reference model. 
Since no rate constraint is enforced, this stage converges quickly in practice. 
During this stage, the task model can be frozen or fine-tuned together with the inserted compression module.

\paragraph{Stage 2: Hysteretic Progressive Optimization.}
In the second stage, we start from the checkpoint obtained after Stage 1, which has already adapted the forward transform $g_a$, rounding quantization module $Q$, and reconstruction transform $g_s$ to the downstream task. 
We then introduce the entropy model and train the full \textsc{PLLC} module. 
The task model is frozen, while the full compression module, including $g_a$, $Q$, $g_s$, and the entropy model, is trainable. 
We optimize the rate--distortion objective $\mathcal{L} = \mathcal{L}_{\mathrm{rate}} + \lambda_t \mathcal{L}_{\mathrm{dist}}$,
where $\lambda_t$ is dynamically updated according to the hysteretic progressive optimization rule described in Section~\ref{subsec:progressive_rate_distortion_optimization}. 
This stage progressively increases the effective rate pressure while preserving the lossless task condition.

\subsection{Scale of the Rate--Distortion Objective}
\label{app:lambda_scale}

The numerical scale of the rate--distortion objective depends on how the rate and distortion terms are normalized. 
In our downstream-task experiments, the distortion term is an averaged task loss, while the rate term is the estimated coding cost of the compressed latent representation. 
Therefore, $\lambda$ should be interpreted together with the relative normalization of these two terms.

We initialize Stage~2 with $\lambda_0 = 2^{25}$ to give task distortion greater weight at the start of training.
The progressive schedule then adjusts $\lambda_t$ based on whether the compressed model meets the reference task performance.

\subsection{Downstream Task-Semantic Compression}
\label{app:downstream_task_semantic_details}

For the controlled and real-world downstream-task experiments, we evaluate \textsc{PLLC} on single-task image classification, multi-task image classification, and semantic segmentation tasks. 
For classification tasks, we insert \textsc{PLLC} into the latent representation before the classification head or heads. 
For segmentation tasks, we insert \textsc{PLLC} into the bottleneck representation between the encoder and decoder, which typically has the smallest spatial resolution. 

\end{document}